\documentclass[11pt]{article}
\usepackage[a4paper,margin=2.3cm]{geometry}
\usepackage[T1]{fontenc}
\usepackage{lmodern}
\usepackage{microtype}
\usepackage{amsmath,amssymb}
\usepackage{graphicx}
\usepackage{booktabs}
\usepackage[numbers,sort&compress]{natbib}
\usepackage{xcolor}
\usepackage[colorlinks=true,linkcolor=blue!50!black,citecolor=blue!50!black,urlcolor=blue!50!black]{hyperref}
\usepackage{url}
\definecolor{vblue}{HTML}{257DE0}

\title{\textbf{Physics-Aware Retargeting and Minute-Scale\\ Motion Tracking on a Real Robot}}
\author{Huy Quang Dao\thanks{Equal contribution.} \and Le Chuong Nguyen\footnotemark[1]}
\date{December 2026\\[4pt]\small Project page: \url{https://huy-quang-dao.github.io/instantTrack/real/}}

\begin{document}
\maketitle

\begin{abstract}
We show that a whole-body motion tracking policy trained in 15 minutes on one GPU can run on a real humanoid robot when two things match the hardware: the reference motions and the training robot. The reference motions come from physics-aware retargeting performed on a model of the target robot, with its joint friction and self-collisions; the tracking policy is trained with InstantTrack~\cite{instanttrack2026}, a minute-scale world-model trainer, on a training robot with the same physical effects and domain randomization. We verify the approach on a Unitree G1. Retargeting on the robot model removes nearly all self-penetrating reference frames (26.9\,\% $\rightarrow$ 0.5\,\%); the policy trained on these motions reaches zero failed clips on all 48 LAFAN1 clips after 9 minutes, survives 178 of 180 sim-to-sim runs on an independent robot model under perturbations (165 of 180 with idealized-robot retargeting and the same training recipe), and keeps 100\,\% survival under 20\,ms of latency where the baseline drops to 82\,\%. The exported policy runs on the robot's onboard computer in 3.9\,ms per step and performed seven LAFAN1 segments on the real G1, including dances and a fight sequence with a jump. Code, logs and videos are public.
\end{abstract}

\section{Introduction}

Whole-body motion tracking for humanoids now trains fast: one differentiable world model can learn a tracker for many motions~\cite{liao2026supermimic}, physics-based skills can be learned in seconds~\cite{choi2026instantmimic}, and InstantTrack~\cite{instanttrack2026} trains a tracker for all LAFAN1~\cite{harvey2020robust} clips in minutes on one GPU. Taking such a policy to hardware raises two questions that training speed does not answer. Are the reference motions possible for the robot? Kinematic retargeting~\cite{joao2025gmr} maps human poses without dynamics, so references can contain interpenetrating limbs or contacts the actuators cannot produce. And does the training simulator behave like the robot, with its friction, self-collisions, latency and mass distribution?

\begin{figure}[t]
\centering
\includegraphics[width=\linewidth]{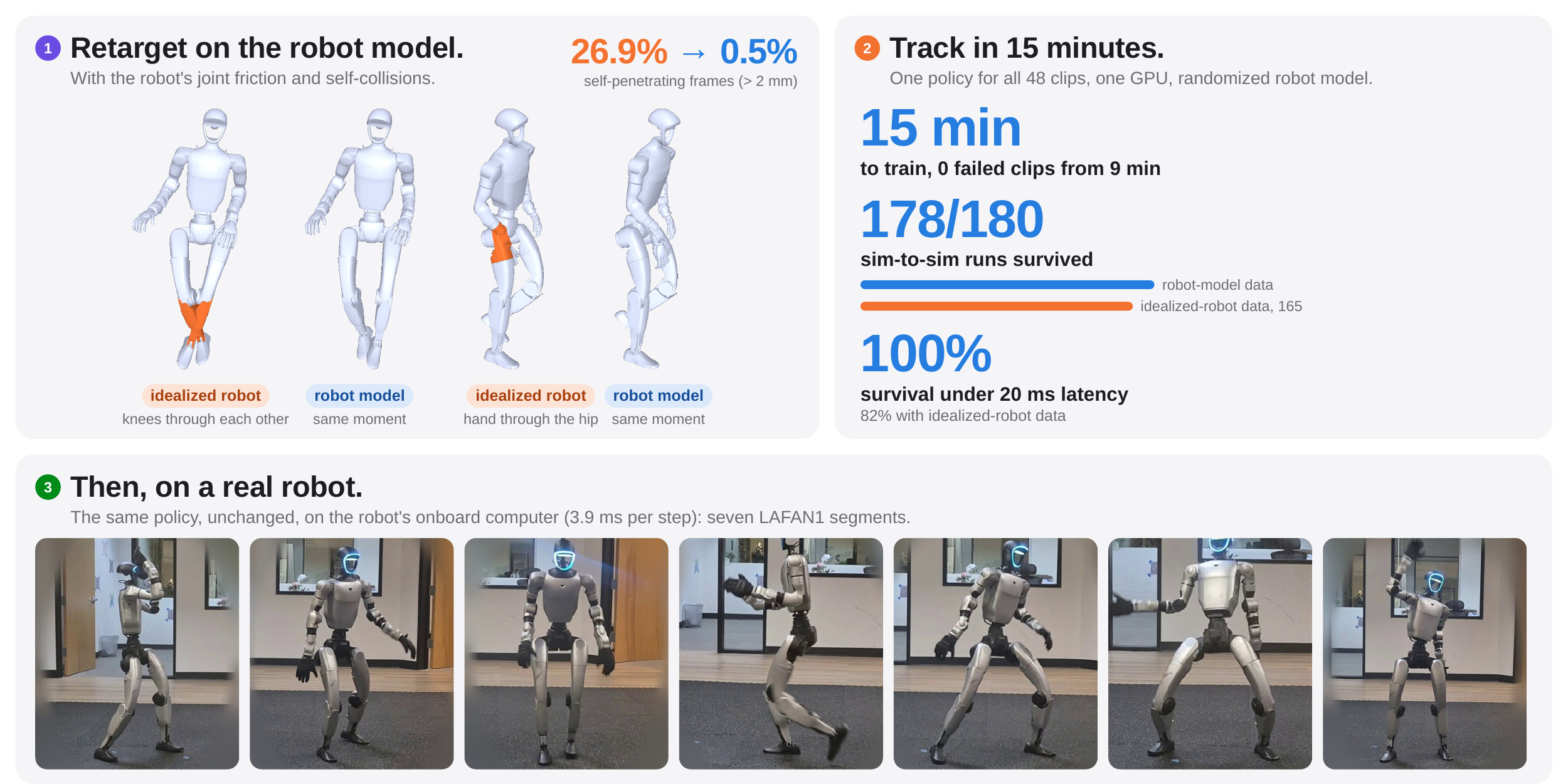}
\caption{\textbf{(1)} Physics-aware retargeting on a model of the robot with its joint friction and self-collisions removes the self-penetration of retargeting on an idealized robot (orange: interpenetrating bodies, at the same moment of two LAFAN1 clips). \textbf{(2)} InstantTrack trains one policy for all clips in 15 minutes on one GPU, on a randomized robot model with the same physics; the policy is robust in sim-to-sim on an independent robot model. \textbf{(3)} The policy runs unchanged on a real Unitree G1.}
\label{fig:pipeline}
\end{figure}

We answer both with the same principle, \emph{match the hardware twice}: retarget on a model of the robot that will perform the motion, and train on a robot model with the same physical effects plus randomization (Figure~\ref{fig:pipeline}). Our contributions:
\begin{itemize}
\item a recipe for real-robot motion tracking in 15 minutes of training, combining physics-aware retargeting on the robot model (we use the open-source blinkReactor~\cite{blinkreactor2026}, a reproduction of ReActor~\cite{muller2026reactor}) with a training robot model and randomization measured step by step against an independent robot model;
\item evidence that the data matters: the same 15-minute recipe on physically retargeted data is more robust in sim-to-sim, most visibly under latency;
\item a deployment path on public robot software, with a controller that matches the training observation to $5\times10^{-7}$ and in-place motion segments for small spaces;
\item real-robot runs on a Unitree G1.
\end{itemize}

\section{Method}

\subsection{Reference motions: retargeting on the robot model}
\label{sec:retarget}

Physics-aware retargeting produces the robot's own simulated motion rather than a kinematic copy of the human pose: a tracking policy drives the simulated robot towards targets derived from the human skeleton~\cite{wang2026spark}, while an upper level adjusts the targets where the robot cannot follow~\cite{muller2026reactor}. The resulting motion is only as physical as the simulated robot. We therefore retarget on a robot model that includes the effects the real robot has to deal with: per-motor joint friction from the manufacturer's actuator model (friction loss $F_s$ and viscous damping $F_d$, $\tau_f = F_s\tanh(\dot q/v_a)+F_d\dot q$), and self-collisions between the limbs and the trunk, approximated by box proxies at 85\,\% of each collision mesh's bounding box. We use blinkReactor's implementation of this configuration (\texttt{retarget\_real}); it keeps a small residual root force during retargeting (0.4\,\% of the robot's weight on average).

\subsection{Tracking: a training robot that matches the hardware}
\label{sec:track}

InstantTrack trains one policy for all clips with a differentiable world model and policy optimization through imagined rollouts, on 4096 parallel MuJoCo Warp environments~\cite{todorov2012mujoco,zakka2026mjlab}. The policy observes ten steps of joint positions and velocities, base angular velocity, gravity direction, its previous action and the reference orientation, and outputs joint position targets at 50\,Hz. For the real robot, the training robot adds the same joint friction and self-collision proxies as retargeting, and randomizes per episode: friction loss and damping ($\times0.5$--$2$), rotor armature ($\times0.4$--$1.2$), torso mass ($\times0.9$--$1.5$, with a centre-of-mass shift), other link masses ($\times0.95$--$1.15$), motor stiffness and damping ($\times0.9$--$1.1$), command delay (0--20\,ms) and velocity pushes, on top of floor friction, encoder offsets and observation noise. Training stops after 15 minutes.

\subsection{Deployment}
\label{sec:deploy}

The policy, its reference motion and gains are exported to one ONNX file and run by a controller state inside the robot vendor's public deployment framework~\cite{unitreerllab}, on the robot's onboard computer: observation from encoders and IMU, policy at 50\,Hz, PD targets at 1\,kHz, heading alignment at take-over, joint-limit clipping, and damping on a fall or a non-finite action. Before reaching the robot, every controller change runs unchanged against a simulated robot over the robot's own DDS interface. Since full motion-capture clips travel across a room, we play \emph{in-place segments}: 10--25\,s parts of a clip whose pelvis stays within about 1\,m of its start and that begin calm and upright.

\section{Experiments on a Unitree G1}

We train on the 48 LAFAN1 clips that a free-standing robot can perform. \emph{Real-robot-model retargeting} denotes the data of Section~\ref{sec:retarget}; \emph{idealized-robot retargeting} the same physics-aware retargeting on a frictionless robot without self-collisions; \emph{kinematic} the public kinematic G1 retarget. Sim-to-sim tests use CPU MuJoCo with explicit PD at 1\,kHz and torque limits, on the training scene and on the manufacturer's independent G1 model~\cite{unitreemujoco} (different masses and armature, joint damping and friction), with 10 or 20\,ms latency, observation noise, $\pm15\,\%$ gain errors, 5\,\% heavier links, 0.5\,m/s pushes or floor friction $\times0.7$; seven clips, four seeds, 60\,s runs; a run fails at the training termination.

\begin{figure}[t]
\centering
\includegraphics[width=0.52\linewidth]{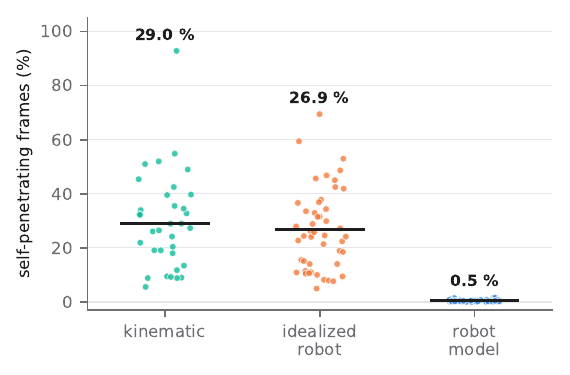}\hfill
\includegraphics[width=0.46\linewidth]{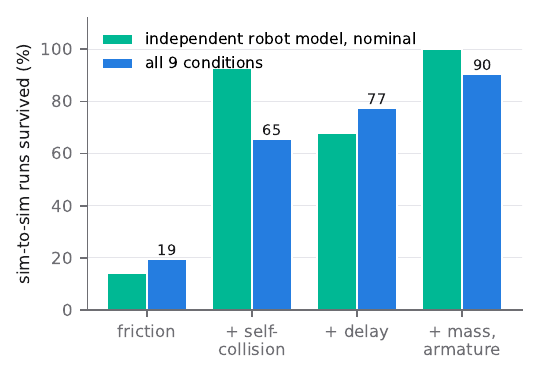}
\caption{\emph{Left:} frames with self-penetration deeper than 2\,mm per clip (dots) and over the data set (bars), measured with the training robot's collision proxies. \emph{Right:} sim-to-sim survival as physical effects are added to the training robot (development ladder on earlier data of 34 clips, one seed per step).}
\label{fig:selfpen}
\end{figure}

\paragraph{Retargeting on the robot model removes self-penetration.} In the kinematic and idealized-robot data, 29.0\,\% and 26.9\,\% of the frames have limbs interpenetrating by more than 2\,mm, up to 70--90\,\% in some clips (Figure~\ref{fig:selfpen}, left). Retargeting on the robot model brings this to 0.5\,\%, with every clip near zero. The motions also lose what the robot cannot do: the highest jump in the data set drops from 40 to 25\,cm of pelvis rise. All 49 candidate clips retarget without failure.

\paragraph{The training robot crosses the sim-to-sim gap.} Figure~\ref{fig:selfpen} (right) adds one physical effect at a time. With joint friction alone, only 4 of 28 nominal runs survive on the independent robot model: the arms collide with the torso and the hands with the thighs, which a collision-free training robot never learns to avoid. Self-collisions bring it to 26 of 28, command delay makes the policy robust to latency, and mass and armature randomization complete the training robot: 28 of 28 nominal runs and 90\,\% over all conditions, after 15 minutes of training.

\begin{figure}[t]
\centering
\includegraphics[width=0.95\linewidth]{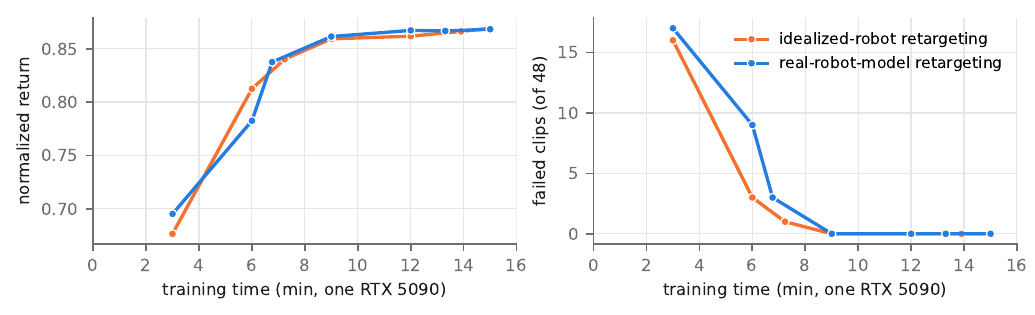}
\caption{Training on all 48 clips: evaluation on every clip without randomization, over wall-clock time.}
\label{fig:training}
\end{figure}

\paragraph{15 minutes are enough.} On the real-robot-model data, the policy fails no clip in the training evaluator from 9 minutes on, with a final normalized return of 0.868, in the same training time as on idealized-robot data (Figure~\ref{fig:training}). On a second data set, 149 dance clips of AMASS~\cite{mahmood2019amass} retargeted the same way, it reaches zero failed clips after 12 minutes.

\begin{figure}[t]
\centering
\includegraphics[width=\linewidth]{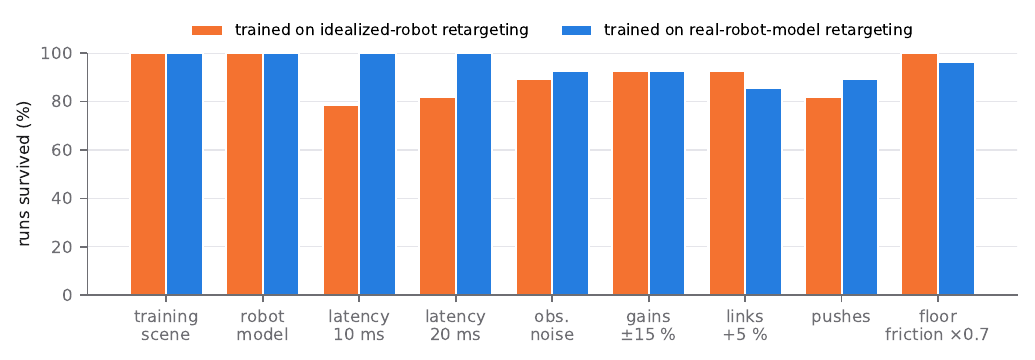}
\caption{Sim-to-sim survival per condition (7 clips $\times$ 4 seeds each), same 15-minute training recipe on the two data sets.}
\label{fig:sweep}
\end{figure}

\paragraph{Physical data makes a sturdier policy.} Table~\ref{tab:data} and Figure~\ref{fig:sweep} compare the same 15-minute recipe on the two physics-aware data sets. Training on real-robot-model data gives 240 of 252 surviving runs (229 with idealized-robot data) and 178 of 180 on the five clips that fit a small area (165). The gain is largest under latency: 100\,\% survival at 10 and 20\,ms, against 79\,\% and 82\,\%. Per clip, dance, fight, walk and sprint clips improve; the jump clip gets harder (26 vs 32 of 36 runs).

\begin{table}[t]
\centering
\caption{Same training recipe (15 minutes), different reference motions: sim-to-sim survival.}
\label{tab:data}
\small
\begin{tabular}{lccc}
\toprule
training data (48 LAFAN1 clips) & all runs & 5 clips & robot model, nominal\\
\midrule
physics-aware, idealized robot & 229/252 & 165/180 & 28/28\\
physics-aware, real-robot model & \textbf{240/252} & \textbf{178/180} & \textbf{28/28}\\
\bottomrule
\end{tabular}
\end{table}

\paragraph{Deployment.} The C++ controller's observation equals the Python reference to $4.8\times10^{-7}$ over 500 random states, and the Python reference equals the training environment to $1.7\times10^{-6}$. On the G1's onboard computer one policy step takes 3.9\,ms on average and 8.3\,ms at most (50\,Hz budget: 20\,ms). We selected 15 in-place segments (pelvis within 0.3--1.2\,m of the start); 14 survive all 16 sim-to-sim runs under perturbations and one 15 of 16.

\begin{figure}[t]
\centering
\includegraphics[width=\linewidth]{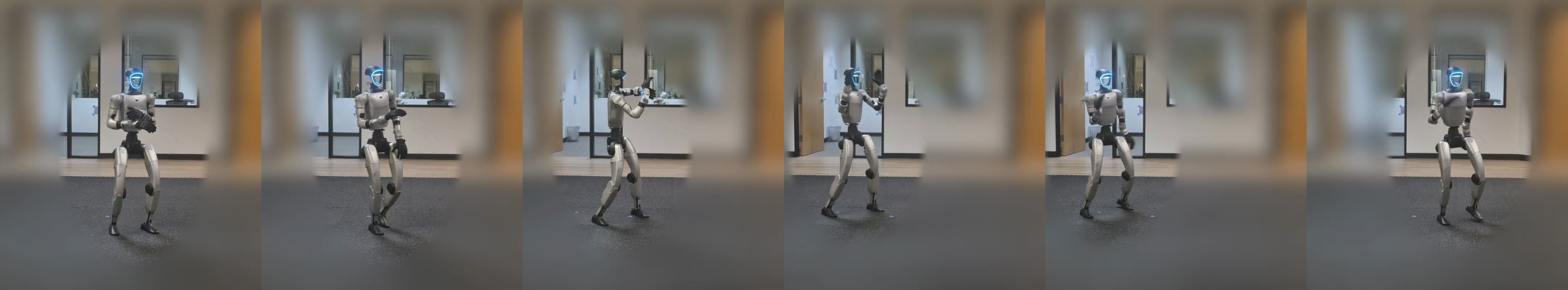}
\caption{A real Unitree G1 performing a LAFAN1 segment with the 15-minute policy (frames 4\,s apart).}
\label{fig:real}
\end{figure}

\paragraph{Real robot.} The 15-minute policy ran on a Unitree G1 (29 degrees of freedom), with the controller on the onboard computer, on seven segments: dance2\_subject1 (9.5--22.5\,s and 56.5--69.9\,s), dance2\_subject3 (40.5--57.6\,s), dance2\_subject4 (88.5--111.4\,s), dance1\_subject2 (13--23.4\,s), dance1\_subject3 (6--30.1\,s) and the fight sequence of fight1\_subject3 (127.5--146.8\,s, with a 25\,cm jump). Figure~\ref{fig:real} shows one of them; all videos are on the project page~\cite{page2026}. Before and after each motion the robot stands in a separate standing controller.

\section{Limitations}

Each configuration was trained with one seed (seed-to-seed variation of sim-to-sim survival is about $\pm5\,\%$ in our sweeps), the ladder of Figure~\ref{fig:selfpen} was measured during development on earlier data, and the real-robot evaluation is qualitative, on segments of a small floor area.

\section{Conclusion}

Matching the hardware twice, in the reference motions and in the training robot, lets a tracking policy trained in 15 minutes on one GPU run on a real humanoid. Retargeting on the robot model removes self-penetration from the data and makes the policy markedly more robust, especially to latency, at no cost in training time; self-collisions were the largest single step across the gap to an independent robot model.

\paragraph{Acknowledgements.} We build on SuperMimic~\cite{liao2026supermimic}, supermimic\_vibed~\cite{zhang2026supermimicvibed}, InstantMimic~\cite{choi2026instantmimic}, BlinkMimic~\cite{blinkmimic2026}, ReActor~\cite{muller2026reactor} and its open-source reproduction blinkReactor~\cite{blinkreactor2026}, SPARK~\cite{wang2026spark}, mjlab~\cite{zakka2026mjlab}, MuJoCo~\cite{todorov2012mujoco}, Unitree's public \texttt{unitree\_rl\_lab}, \texttt{unitree\_sdk2} and \texttt{unitree\_mujoco}, LAFAN1~\cite{harvey2020robust} and AMASS~\cite{mahmood2019amass}. This is independent work, not affiliated with or endorsed by the authors of these works or by Unitree.

\paragraph{Code.} \url{https://github.com/Huy-Quang-Dao/instantTrack}, branch \texttt{instanttrack-blinkreactor} (training robot, deployment, logs in \texttt{results/real/}, figures from \texttt{report/make\_figures.py}).

\bibliographystyle{unsrtnat}
\bibliography{refs}
\end{document}